\documentclass[conference]{IEEEtran}
\usepackage{times}

\usepackage[numbers,sort&compress]{natbib}
\usepackage{balance}
\usepackage[bookmarks=true]{hyperref}

\usepackage{amsmath,amssymb}
\usepackage{graphicx}
\usepackage{booktabs}
\usepackage{array}
\usepackage{capt-of}
\usepackage{xcolor}

\newcommand{\projecturl}{https://capfab.github.io/seebfm-media/}

\hypersetup{
  pdftitle={SeeBFM: Behavior Foundation Model That Sees},
  pdfauthor={Thanh Ly, Truong-Duy Dang, Hung Nguyen, Duy M. H. Nguyen, Vien Anh Ngo, An T. Le},
  pdfkeywords={behavior foundation models, promptable control, humanoid locomotion, perception},
  hidelinks
}
\definecolor{seebfm}{HTML}{076946}

\begin{document}

\makeatletter
\let\seebfm@maketitle\@maketitle
\renewcommand{\@maketitle}{\seebfm@maketitle\begin{center}
  \includegraphics{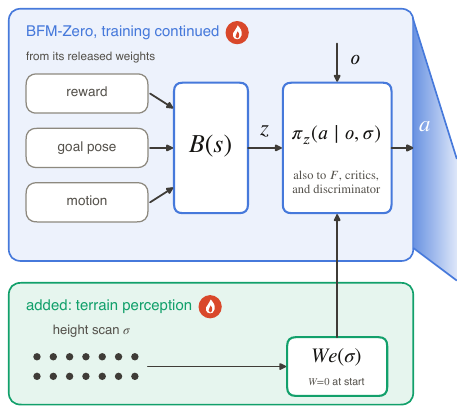}\includegraphics{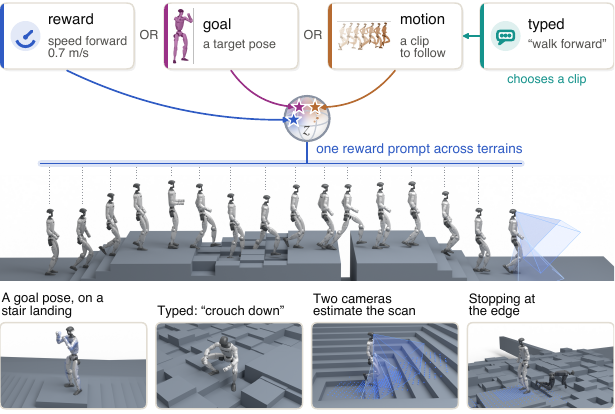}\\[1pt]
  \makebox[220.1pt]{\small (a)}\makebox[295.9pt]{\small (b)}
\end{center}
\vspace{-6pt}
\setcounter{figure}{0}
\captionof{figure}{(a) The backward network $B$ embeds body states $s$ to form a prompt $z$. The policy $\pi_z$ chooses a joint action $a$ from body observations $o$ and a height scan $\sigma$. A projection $W$ maps the output of scan encoder $e$ into the policy. We initialize $W$ at zero. The forward network $F$ also uses the scan. (b) We combine three selected simulation trials on one course. All use the same centered $0.7$\,m/s prompt, true heights, and no perturbations. Cones mark camera fields of view. Below are a goal pose, a crouch from the single-prompt text baseline (Appendix~\ref{app:language}), and a scan estimated from depth. At right, we overlay two trials from the same start at $5.92$\,s. Asked to walk backward, SeeBFM stops at a box edge. The darker robot, trained without a scan, falls.}
\label{fig:hero}
\vspace{6pt}}
\makeatother

\title{SeeBFM: Behavior Foundation Model That Sees}

\author{Thanh Ly\textsuperscript{1,\dag}, Truong-Duy Dang\textsuperscript{1},
  Hung Nguyen\textsuperscript{2}, Duy M.\,H. Nguyen\textsuperscript{3,4,5},
  Vien Anh Ngo\textsuperscript{1}, An T. Le\textsuperscript{1,6,\dag}\\[3pt]
  {\small\textsuperscript{1}CAIR, VinUni, Vietnam\quad \textsuperscript{2}UC San Diego, USA\quad
  \textsuperscript{3}DFKI, Germany\quad \textsuperscript{4}University of Stuttgart, Germany\quad
  \textsuperscript{5}IMPRS-IS, Germany}\\
  {\small\textsuperscript{6}IAS, TU Darmstadt, Germany\quad \textsuperscript{\dag}corresponding authors:
  \href{mailto:an@robot-learning.de}{\texttt{an@robot-learning.de}}}\\[4pt]
  {\small\href{\projecturl}{\textcolor{seebfm}{\texttt{\projecturl}}}}}

\maketitle

\begin{abstract}
Can a humanoid climb stairs with the same prompt it uses to walk on flat ground?
We introduce SeeBFM, a behavior foundation model for humanoid whole-body control. We fine-tune BFM-Zero on motions paired with terrain. A local height scan lets the policy adjust its gait, while the task encoder uses only body states.
We test both controllers on a simulated Unitree G1 with six reward prompts computed before fine-tuning. With training perturbations enabled, SeeBFM completes $48.1\%$ of stair ascents and BFM-Zero completes none.
In a separate test with recomputed prompts, we estimate the scan from depth images. The robot still climbs but falls more often than with exact heights.
When asked to walk backward, SeeBFM often stays upright by stopping at an edge. We therefore measure speed in the requested direction alongside crossings and falls.
\end{abstract}

\section{Introduction}

BFM-Zero~\citep{bfmzeroICLR2026} controls a Unitree G1 on flat ground using proprioception alone. At the first riser of a simulated staircase, its median foot clearance was $-1.0$\,cm. After we continued training with a local height scan, the median rose to $+8.8$\,cm. We estimated clearance from ankle heights relative to the top of the step. Each controller encoded the same $0.7$\,m/s walking reward separately (Appendix~\ref{app:traversal}).

A behavior foundation model encodes a task as a vector called a \emph{prompt}. Users can specify new tasks after training. Further training can change both the vector assigned to a reward and the gait that vector elicits. Can we teach the robot to climb while keeping the original vector fixed?

The forward-backward representation~\citep{touati2021fb,fbcpr2025} gives us a way to separate these effects. We can describe a desired body state without specifying the ground under each foot. To reach that state, the robot must adapt its step to the ground. In SeeBFM, the backward network embeds body states alone. The forward network uses a scan to predict which states the robot will visit after an action (Fig.~\ref{fig:hero}).

P-BFM~\citep{pbfm2026} also separates task encoding from terrain perception. We test how continued training affects existing prompts. We first reuse BFM-Zero's vectors, then recompute them for the same rewards. To test whether the policy uses local geometry, we replace the scan with a level surface or train without it. We also test how often the robot falls when two depth cameras supply only a partial view.

We measure speed as well as traversal. A robot asked to walk backward can avoid a fall by stopping at a box edge.
\section{Related Work}

\textbf{From rewards to prompts.}
A forward-backward model encodes rewards as weighted averages of embeddings~\citep{touati2021fb}. FB-CPR adds a discriminator to encourage imitation~\citep{fbcpr2025}. BFM-Zero uses this approach to control a physical Unitree G1 with rewards, goal poses, or reference motions~\citep{bfmzeroICLR2026}. \citet{sikchi2025} use additional interactions to optimize prompts for a fixed actor. We test fixed prompts after updating the actor.

\textbf{Reusing a reward across terrains.}
P-BFM~\citep{pbfm2026} encodes body states without a scan. Its policy uses depth images to adapt the gait under a fixed reward vector. The authors \href{https://github.com/Roboparty/P-BFM/blob/6bbee90e3b03cee8d8b5be9548b6eaa311464b3d/README.md\#L72-L92}{train from scratch} with $40$ flat-ground LAFAN1 motions. Their discriminator takes body features and a prompt. The policy also accepts heading and planar velocity targets. Without a velocity target, the robot can step in place during tracking~\citep{pbfm2026}. We test the effect of adding both targets under walking rewards (Section~\ref{sec:pbfm}).

We continue training BFM-Zero on motions paired with terrain. As in T-GMP~\citep{tgmp2026}, our discriminator uses terrain to assess motion. Should the task encoder also use terrain? \citet{beliefb2025} found that conditioning the backward network on inferred dynamics smoothed action values and reduced performance. We test a different input, an observed height scan (Appendix~\ref{app:tracking}).

\textbf{Terrain and motion.}
TACT-ful plans footholds from terrain costs~\citep{tactful2026}. Other controllers generate and track whole-body motions from a velocity command~\citep{gti2026} or a target heading~\citep{ethgentrack2026}. Perceptive BFM adapts contacts and timing through residual branches with zero-initialized gates~\citep{perceptivebfm2026}. PGMT uses the desired motion to select which parts of a height scan to inspect~\citep{pgmt2026}.

A reference also specifies when to perform a gesture. Text2BFM generates sequences of behavioral latents from language~\citep{text2bfm2026}. We retrieve a motion from a library and encode one prompt per step.

\textbf{Adding perception to a pretrained policy.}
ViBe adds visual features to a tracker through low-rank adapters~\citep{vibe2026}. Ada-BFM~\citep{adabfm2026} freezes the ScaleBFM actor~\citep{scalingbfm2026} and trains a depth-conditioned adapter for each interaction domain. Perceptive SONIC learns corrections to a frozen controller's joint actions and distills them into a depth policy~\citep{perceptivesonic2026}. We train the new scan connections and all pretrained weights together.

PRIOR reconstructs height maps as an auxiliary task when learning from depth and proprioception~\citep{prior2026}. We predict the scan directly so we can test depth estimation with a fixed policy.
\section{Method}
\label{sec:method}

\begin{figure*}[t]
  \centering
  \includegraphics[width=\textwidth]{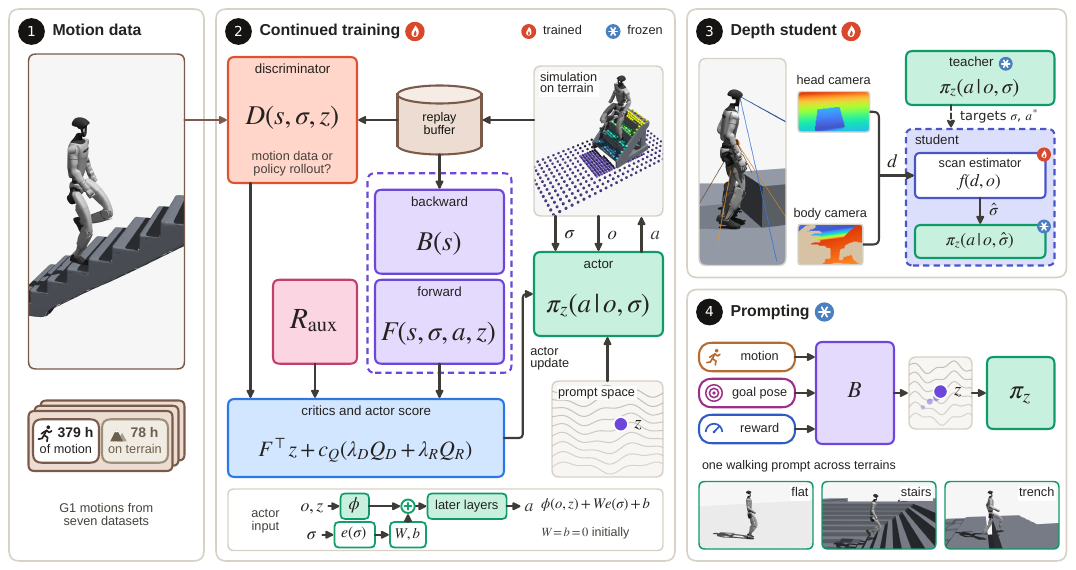}
  \caption{(1) We pair motions with terrain. (2) We continue training BFM-Zero. The actor combines the task score $F^\top z$ with two critic estimates. $Q_D$ predicts rewards from the motion discriminator $D$ and $Q_R$ predicts auxiliary penalties $R_{\rm aux}$. Equation~\eqref{eq:actor} gives the weights $c_Q,\lambda_D,\lambda_R$ and the rule for combining paired estimates. The inset shows the actor's prompt branch. (3) We freeze the actor and train $f$ to predict the teacher's scan $\sigma$ and match its action $a^*$. The student estimates $\hat\sigma$ from depth images $d$ and body observations $o$. We show clean images. (4) A reward or goal gives one fixed prompt. A motion supplies a new prompt at each step.}
  \label{fig:pipeline}
\end{figure*}

\subsection{Body states and terrain}

At the first riser, the robot needs to change its step while the task stays fixed. We separate what the actor observes from the body states used to describe the task (Fig.~\ref{fig:pipeline}).

Proprioception includes joint angles and velocities, projected gravity, and base angular velocity. The actor's observation $o$ adds the previous action and a four-step history. The body state $s$ combines current proprioception with link poses and velocities available in simulation. We measure pelvis height relative to the mean ground height below it.

Given a prompt $z$ and a local height scan $\sigma$, the actor samples $a\sim\pi_z(\cdot\mid o,\sigma)$ during training. Each component of $a\in[-1,1]^{29}$ sets a joint-angle offset from the default pose. At evaluation we use the noise-free action $\mu(o,\sigma,z)$.

For fixed $z$, let $S_t$ be the body state at control step $t$. Given current state $s$, scan $\sigma$, and action $a$, the successor measure counts discounted visits to a set $\mathcal Y$ of future body states~\citep{fbcpr2025}. With discount $\gamma\in(0,1)$ and lag $k$, it is
\begin{equation}
 M^{\pi_z}(s,\sigma,a,\mathcal Y)
 =\sum_{k=0}^\infty \gamma^k\,
 \Pr_{\pi_z}(S_{t+k+1}\in\mathcal Y\mid s,\sigma,a).
\label{eq:occupancy}
\end{equation}
The next state has unit weight. We average over future scans and suppress histories in the notation. A local scan can conceal terrain, so we do not assume that $(s,\sigma)$ is Markov.

Let $\rho$ be the distribution of body states in replay. The forward and backward networks map their inputs to $\mathbb R^{256}$. Their inner product approximates the density of future visits relative to $\rho$ at body state $y$~\citep{touati2021fb,bfmzeroICLR2026}.
\begin{equation}
 M^{\pi_z}(s,\sigma,a,\mathrm{d}y)
 \approx F(s,\sigma,a,z)^\top B(y)\,\rho(\mathrm{d}y).
 \label{eq:fbscan}
\end{equation}
For a reward $r(y)$, the action value $Q_r^{\pi_z}$ is the expected discounted return $\int r(y)\,M^{\pi_z}(s,\sigma,a,\mathrm{d}y)$. Substitution gives
\begin{equation}
\begin{aligned}
 u_r &= \mathbb{E}_{y\sim\rho}[r(y) B(y)],\\
 Q_r^{\pi_z}(s,\sigma,a)&\approx F(s,\sigma,a,z)^\top u_r .
\end{aligned}
\label{eq:value}
\end{equation}
For fixed $B$ and $\rho$, we can compute the reward vector $u_r$ once. In Eq.~\eqref{eq:value}, only $F$ depends on the scan. This lets us encode a target pose or motion without a terrain map. A reward for stepping on a particular stair would require more than body features.

\subsection{Adding a scan to the pretrained controller}

BFM-Zero normalizes inputs before the first linear map in the actor and $F$. Appending the scan would change this normalization even with zero weights. Instead, we add the scan to the output of the first block $\phi$. For preprocessed input $x$, scan encoder $e$, projection matrix $W$, and bias $b$, the hidden activation is
\begin{equation}
  h=\phi(x)+W e(\sigma)+b,\qquad W=0,\ b=0\ \text{initially}.
  \label{eq:pathway}
\end{equation}
This preserves the pretrained output for the same $x$. The actor, $F$, the motion discriminator $D$, and the critics $Q_D$ and $Q_R$ each have a separate encoder. Each input branch has its own projection. We train all weights, including those of $B$.

We sample scans at recorded and simulated poses so $D$ can judge motion on its supporting surface. The actor maximizes the task score $F^\top z$ plus weighted estimates of future imitation rewards and auxiliary penalties (Appendix~\ref{app:training}).

\subsection{Reusing and updating prompts}
\label{sec:readout}

Equation~\eqref{eq:value} estimates a return for a given $z$. It does not specify which $z$ to give the actor. We first give both controllers the same \emph{original prompts}, computed with BFM-Zero's pretrained $B$. To test how the updated $B$ encodes the same rewards, we recompute prompts on BFM-Zero's replay states. A large mean embedding can pull distinct prompts in the same direction. We subtract this mean to form \emph{centered prompts}.

Both $B(s)$ and $z$ have Euclidean norm $16$. Let $P(u)=16u/\|u\|_2$ project a nonzero vector $u$ onto this sphere. In each of four draws $j$, we pair $n=600{,}000$ states $s_i$ with reward scores $r_i$. We compute the mean $\bar B=n^{-1}\sum_{i=1}^n B(s_i)$. We use the exponential weights of FB-CPR~\citep{fbcpr2025} implemented in BFM-Zero~\citep{bfmzeroCode2026}. Our centered prompt is
\begin{equation}
 z_r^{(j)}=P\!\left(\sum_{i=1}^n w_i r_i [B(s_i)-\bar B]\right),
 \quad w_i=\frac{e^{10r_i}}{\sum_{\ell=1}^n e^{10r_\ell}} .
 \label{eq:centered}
\end{equation}
We combine the draws as $\hat z_r=P(\sum_{j=1}^4 z_r^{(j)})$. The original prompts omit centering. Weighting and centering can both change direction, so the policy input $\hat z_r$ need not point along the reward vector $u_r$ in Eq.~\eqref{eq:value}. The actor uses $\hat z_r$ directly at execution.

To isolate centering, we also compare both rules on identical draws for each updated encoder (Appendix~\ref{app:prompts}). Without centering, two seeds reach only $0.051$ and $0.153$\,m/s for a $0.3$\,m/s sideways target (Fig.~\ref{fig:centering}).

For a goal pose $g$, SeeBFM uses $P(B(g)-\mu_B)$, where $\mu_B$ estimates the mean embedding across draws. We hold reward and goal prompts fixed throughout an episode. For a motion, we encode the next reference body state $s^{\mathrm{ref}}_{t+1}$ at each step as $z_t=P(B(s^{\mathrm{ref}}_{t+1}))$.

\subsection{Estimating terrain from depth}

At execution, only the actor needs a scan. We can therefore change sensors while holding the actor fixed. The teacher reads $598$ simulator heights up to $1.6$\,m ahead, $0.8$\,m behind, and $0.6$\,m to either side. The student uses the same actor with a recurrent estimate $\hat\sigma=f(d,o)$ from head and torso depth images $d$ and body observations. We first fit the simulator heights. We then penalize errors that change the actor's output (Fig.~\ref{fig:student}).
\section{Evaluation}
\label{sec:eval}

We test prompt reuse, reliance on the scan, and motion in the requested direction.

\subsection{Training and controls}

Our G1 corpus contains $379.2$\,h of motion, including $77.7$\,h on terrain. We use $375.4$\,h for training. Each of three seeds takes $28.8$ million environment steps, about $13$\,h on one H100. Alongside the pretrained BFM-Zero policy, we use two controls.

\textbf{Level scan at test.}
We replace all heights with the center height. This removes local relief from the actor's input.

\textbf{Training without a scan.}
To isolate terrain experience, we hold all scan projections at zero. We match initial weights, motion data, settings, and seeds. Each policy collects its own rollouts.

\begin{figure*}[t]
  \centering
  \includegraphics[width=\textwidth]{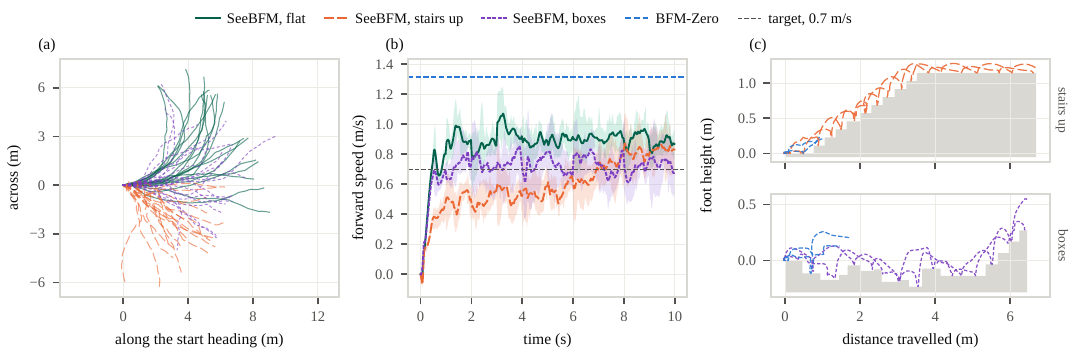}
  \caption{Walking at a target speed of $0.7$\,m/s. Each controller uses its own prompt. We use one checkpoint and $20$ trials per terrain per controller, with rows $4$--$5$ on stairs and boxes. (a) SeeBFM paths relative to the initial heading. (b) Mean forward speed from changes in pelvis position along the current heading, with interquartile range. The dashed blue line marks BFM-Zero's flat-ground mean after the first second. (c) Estimated foot heights above the starting ground in selected trials. Gray shows the surface under SeeBFM's base during two crossings. BFM-Zero's dashed traces end at falls.}
  \label{fig:samewhat}
\end{figure*}

\subsection{Crossings and falls}

We simulate a $29$-DoF Unitree G1 in Isaac Lab with a held-out terrain seed. The robot starts at a random heading on a square platform surrounded by stairs or boxes. We report crossings on difficulty rows $4$--$7$ of ten (numbered $0$--$9$). Risers are about $0.10$--$0.15$\,m high. Boxes of different heights occupy $0.45$\,m grid cells.

Let $(x_t,y_t)$ be the horizontal displacement of the pelvis from the platform center. A \emph{crossing} requires $\max(|x_t|,|y_t|)\geq 2.3$\,m at some step $t$ and no fall during the $20$\,s trial. After the first second, five consecutive steps of non-foot contact count as a \emph{fall}, even after reaching the threshold. All other trials count as \emph{stopped short}, even if the robot keeps moving (Appendix~\ref{app:traversal}).

By default we retain training perturbations. Pushes change each horizontal velocity component by up to $0.5$\,m/s every $1$--$3$\,s. We also vary masses, friction, and default joint angles and add observation noise. A push can help the robot cross, so we repeat the tests without perturbations.

\subsection{Motion in the requested direction}

A robot can cross while turning away from its initial heading (Fig.~\ref{fig:samewhat}a). We test four walks relative to the current pelvis heading. We request $0.3$ or $0.7$\,m/s forward and $0.3$\,m/s backward or leftward. Two more rewards test whole-body control. One adds raised arms to the fast walk. The other rewards turning and leaves translation free~\citep{bfmzeroCode2026}. The pooled crossing rate measures traversal. A successful turn can stay within the platform.

For terrain $T$ and prompt $z$, let $\bar v_T(z)$ be mean pelvis velocity projected onto the requested direction. For turning, we use angular velocity about the world vertical. To measure how much motion persists on terrain, we define the signed speed ratio $\kappa_T(z)$ relative to flat ground.
\begin{equation}
  \kappa_T(z)=\frac{\bar v_T(z)}{\bar v_{\mathrm{flat}}(z)} .
  \label{eq:kappa}
\end{equation}
We average over nonterminal steps across robots and all difficulty levels, grouped by the surface under the pelvis. We omit ratios when the absolute flat-ground mean is at most $0.05$\,m/s or $0.05$\,rad/s. A ratio near one indicates similar speeds. Both speeds can differ from the target.
\section{Results}
\label{sec:results}

\subsection{Traversal with fixed and recomputed prompts}

\begin{table}[t]
  \centering
  \caption{Traversal with training perturbations (\% of attempts). We pool six rewards over three training seeds per policy and one checkpoint for BFM-Zero. Bold marks the highest crossing and lowest fall rates within each prompt group.}
  \label{tab:ablation}
  \small
  \setlength{\tabcolsep}{2.5pt}
  \begin{tabular*}{\columnwidth}{@{\extracolsep{\fill}}lrrrrrr@{}}
    \toprule
    & \multicolumn{2}{c}{Stairs up} & \multicolumn{2}{c}{Boxes} & \multicolumn{2}{c@{}}{Stairs down} \\
    \cmidrule(lr){2-3}\cmidrule(lr){4-5}\cmidrule(l){6-7}
    Policy & Cross & Fall & Cross & Fall & Cross & Fall \\
    \midrule
    \multicolumn{7}{@{}l}{\emph{Original BFM-Zero prompts}} \\
    BFM-Zero & 0.0 & 100.0 & 0.0 & 99.2 & 5.3 & 94.7 \\
    SeeBFM & \textbf{48.1} & \textbf{32.6} & \textbf{26.4} & \textbf{53.5} & \textbf{65.6} & \textbf{19.0} \\
    \midrule
    \multicolumn{7}{@{}l}{\emph{Centered prompts from each updated encoder}} \\
    SeeBFM & \textbf{54.4} & \textbf{11.5} & \textbf{41.0} & \textbf{34.3} & \textbf{68.0} & \textbf{4.9} \\
    Level scan at test & 4.0 & 96.0 & 8.1 & 87.5 & 22.5 & 75.9 \\
    No scan in training & 0.0 & 100.0 & 0.3 & 95.6 & 4.1 & 95.4 \\
    \bottomrule
  \end{tabular*}
\end{table}

We first hold the six prompt vectors fixed (Table~\ref{tab:ablation}, top). SeeBFM completes $326$ of $678$ stair ascents ($48.1\%$) and crosses $190$ of $720$ box fields ($26.4\%$). BFM-Zero completes none of $226$ ascents or $240$ box fields. SeeBFM can thus climb with the original prompts.

With centered prompts from the updated encoder, SeeBFM completes $369$ ascents and crosses $295$ box fields. Across seeds, crossing rates range from $47.3$ to $60.6\%$ on ascents, $32.9$ to $49.6\%$ on boxes, and $64.0$ to $73.8\%$ on descents. For sixteen additional rewards, the pooled rates are $29.8\%$, $18.1\%$, and $55.1\%$, respectively. BFM-Zero again completes no ascents or box crossings.

The two prompt sets differ in both encoder weights and centering. Table~\ref{tab:states} isolates the effect of centering at fixed weights. We use centered prompts for SeeBFM and the no-scan control below because we prioritize traversal. For SeeBFM this choice raises mean absolute speed error over four flat-ground walks from $0.275$ to $0.361$\,m/s.

\subsection{Effect of local geometry}

None of the three policies trained on terrain without a scan completes an ascent (Table~\ref{tab:ablation}, bottom). SeeBFM also relies on local heights at test time. With the actor and prompts fixed, substituting a level scan cuts the ascent rate from $54.4\%$ to $4.0\%$. The robot falls in the remaining $96.0\%$ of attempts.

At the $0.7$\,m/s target, SeeBFM slows on stairs and clears the first riser by an estimated $9.8$\,cm more than BFM-Zero (Fig.~\ref{fig:samewhat}). On flat ground, both exceed the target. Median forward speeds are $0.89$ and $1.31$\,m/s, respectively (Appendix~\ref{app:traversal}).

\subsection{Stopping short of the target distance}
\label{sec:stop}

\begin{figure}[t]
  \centering
  \includegraphics[width=\columnwidth]{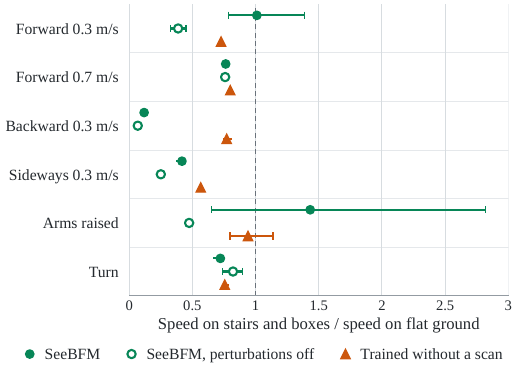}
  \caption{Speed relative to flat ground. We average $\kappa_T$ over ascents, descents, and boxes for each seed. Turning uses yaw rate. Points and lines show the mean and range over three seeds. Without perturbations, we omit one seed each for slow forward walking and walking with raised arms because flat-ground speed is near zero. The dashed line marks equal speeds.}
  \label{fig:relief}
\end{figure}

\begin{figure*}[t]
  \centering
  \includegraphics[width=\textwidth]{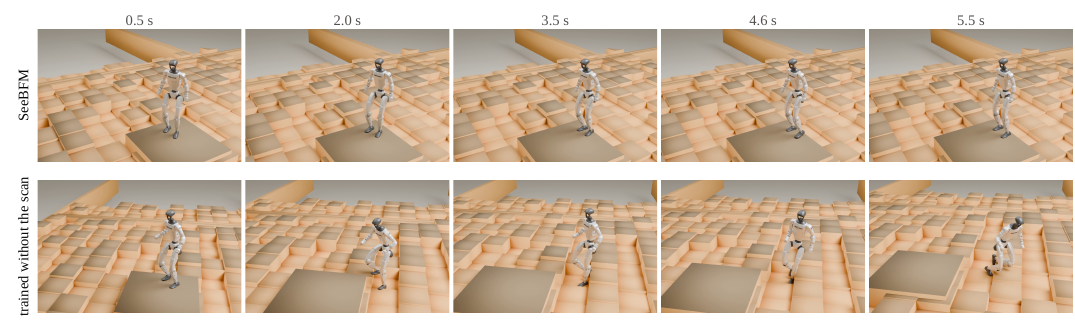}
  \caption{Backward walking at a target speed of $0.3$\,m/s from the same start on boxes (row $6$). SeeBFM stops at the edge (top). The controller trained without a scan steps off the edge (bottom). At $4.76$\,s it meets the fall criterion of five consecutive steps of non-foot contact.}
  \label{fig:backward}
\end{figure*}

With perturbations, both forward walks complete nearly every ascent (Table~\ref{tab:byreward}). Removing perturbations reduces crossings across all six rewards from $54.4\%$ to $27.6\%$ and falls from $11.5\%$ to $0.6\%$. The fast walk still completes all $114$ ascents. At the slower target of $0.3$\,m/s, SeeBFM completes $29$ of $109$ and stops short in the other $80$. Restoring pushes alone helps the slower walk cross (Appendix~\ref{app:traversal}).

The effect of terrain also depends on direction. With perturbations, the fast walk retains $76\%$ of its flat-ground speed and turning retains $72\%$ of its yaw rate (Fig.~\ref{fig:relief}). Sideways walking retains $42\%$ and backward walking only $12\%$. A small flat-ground speed can inflate the ratio. For walking with raised arms, one seed reaches $2.82$ because its flat-ground speed is only $0.093$\,m/s.

Under the backward reward on boxes, SeeBFM crosses in $7$ of $134$ trials, stops short in $68$, and falls in $59$. The no-scan control retains $77\%$ of its backward speed and $57\%$ of its sideways speed across stairs and boxes. Yet it falls in all $124$ backward trials on boxes (Fig.~\ref{fig:backward}).

Backward walking accounts for only $3.4\%$ of moving time in the terrain demonstrations. In two runs, we added $30.2$\,h of backward and sideways demonstrations to test whether more examples would restore speed. Both runs improved tracking on held-out retargeted clips. Backward speed increased mainly on descents, while sideways speed fell on stairs and boxes (Appendix~\ref{app:tracking}).

\subsection{Depth estimation and visibility}

The teacher sees ground behind the robot that the two forward-facing cameras miss. We train three scan estimators for one frozen actor (Fig.~\ref{fig:studentfalls}). With perturbations and six rewards pooled, the student completes $45\%$ of ascents and its teacher completes $47\%$. On boxes, the rates are $32\%$ and $40\%$. On descents, similar crossing rates ($70\%$ and $74\%$) conceal a large difference in falls ($28\%$ and $4\%$).

To test the role of visibility, we supply exact heights wherever either camera saw the ground in the last $2$\,s. Elsewhere we assume level ground (Fig.~\ref{fig:studentview}). Fall rates remain within six percentage points of the student's on every terrain. The actor can still fall with exact heights on visible ground.

\subsection{Explicit commands for heading and velocity}
\label{sec:pbfm}

\begin{table*}[t]
  \centering
  \caption{Traversal without perturbations on rows $4$--$7$ (\% of attempts). The fast walk targets $0.7$\,m/s forward. Bold marks higher crossing and lower fall rates within each pair. We test one P-BFM checkpoint over three evaluation seeds in MJLab. In Isaac Lab we test one BFM-Zero checkpoint, three SeeBFM training seeds, and three depth estimators for one frozen actor.}
  \label{tab:pbfm}
  \small
  \setlength{\tabcolsep}{4pt}
  \begin{tabular*}{\textwidth}{@{\extracolsep{\fill}}ll*{9}{>{\raggedleft\arraybackslash}p{24pt}}@{}}
    \toprule
    & & \multicolumn{3}{c}{Fast walk, crossings} & \multicolumn{3}{c}{Four walks, crossings} & \multicolumn{3}{c@{}}{Four walks, falls} \\
    \cmidrule(lr){3-5}\cmidrule(lr){6-8}\cmidrule(l){9-11}
    Policy & Terrain input & Up & Boxes & Down & Up & Boxes & Down & Up & Boxes & Down \\
    \midrule
    BFM-Zero & None & 0.0 & 0.0 & 0.0 & 0.0 & 0.0 & 4.4 & 100.0 & 100.0 & 95.6 \\
    \midrule
    P-BFM, prompt only & One depth camera & 3.5 & \textbf{92.4} & \textbf{99.3} & 2.5 & \textbf{42.7} & 62.7 & \textbf{10.7} & \textbf{15.9} & \textbf{6.0} \\
    P-BFM, with root instructions & One depth camera & \textbf{97.2} & 84.7 & 93.1 & \textbf{38.6} & 39.5 & \textbf{71.4} & 27.5 & 41.7 & 15.3 \\
    \midrule
    SeeBFM, depth student & Two depth cameras & 98.3 & \textbf{85.4} & \textbf{97.2} & \textbf{43.7} & 35.0 & \textbf{43.0} & 24.3 & 35.0 & 16.3 \\
    SeeBFM, teacher & True heights & \textbf{100.0} & 81.2 & 97.0 & 33.6 & \textbf{35.6} & 38.5 & \textbf{0.9} & \textbf{13.5} & \textbf{1.4} \\
    \bottomrule
  \end{tabular*}
\end{table*}

Can an explicit command help the robot keep moving? P-BFM accepts a target heading and planar velocity alongside the prompt~\citep{pbfm2026}. We test the authors' demo policy~\citep{pbfmDemo2026} with and without both root instructions. Table~\ref{tab:pbfm} compares the $0.7$\,m/s forward walk with all four walks pooled.

Adding both targets raises P-BFM's ascent rate from $3.5\%$ to $97.2\%$ for the fast walk. For the same walk, the prompt alone yields more crossings on boxes and descents. Across the four walks, adding targets increases falls on every terrain. For slow forward walking, P-BFM with instructions completes $75\%$ of descents, compared with $6\%$ for the SeeBFM teacher.

Pooling the four walks also reveals a trade-off for SeeBFM. On ascents the depth students cross more often than the three teachers ($43.7\%$ versus $33.6\%$) and fall more often ($24.3\%$ versus $0.9\%$). Only the comparison within P-BFM isolates the joint effect of both instructions. We match nominal terrain settings and crossing rules across systems, but simulators, sensors, inference data, and training differ (Appendix~\ref{app:traversal}).

\subsection{Transfer to other tasks}

\textbf{Rewards and goals.} On flat ground, the fast forward, backward, and sideways rewards elicit the requested direction in every seed. The arms-raised walk earns less reward than BFM-Zero in every seed and barely moves forward in one. Across $21$ goal poses, median pelvis-relative error on flat ground rises from $59$\,mm for BFM-Zero to $79$\,mm for SeeBFM (Table~\ref{tab:goal}). On ascending stairs, SeeBFM falls less often ($30\%$ versus $77\%$) but ends farther from the target ($115$ versus $78$\,mm).

\textbf{Reference motions.} On held-out flat motions, the earth mover's distance between reference and executed joint-angle distributions falls from $0.93$ to $0.67$--$0.68$\,rad. A robot can reproduce a walking cycle on the bottom step. We therefore also measure whether the pelvis rises at least half as far as the reference. On $257$ reference ascents, SeeBFM meets this criterion in $23.7$--$26.5\%$ of cases across seeds, compared with $16.3$--$18.7\%$ for the no-scan control and $15.2\%$ for BFM-Zero (Appendix~\ref{app:tracking}).

\textbf{Text requests.} On flat ground, motion retrieval passes $7$ of $11$ commands, compared with $2$ for a single prompt (Table~\ref{tab:text}). On the $125$ requests used to tune retrieval, the system chooses and executes the correct response in $73\%$ of flat-ground trials and $53\%$ on both ascending stairs and boxes. We hold the choice fixed, so execution accounts for the drop (Appendix~\ref{app:language}).
\section{Discussion and limitations}

Lifting a foot higher and stopping at an edge can both prevent a fall. Measuring speed alone can favor a robot that walks off the edge. We recommend reporting crossings, falls, and speed in the requested direction together.

One task vector suffices to request a walk because the reward specifies speed and direction. Extra root commands helped P-BFM's fast walk on ascents but hindered it on boxes.

Why SeeBFM stops remains open. Our extra demonstrations passed a tracking test that the robot could satisfy on the bottom step. Selecting demonstrations by vertical progress would test whether this bias matters.

We tested a scan input to $B$ in one seed at an intermediate checkpoint. We selected the centered readout on the evaluation tasks, so its advantage on new tasks remains open. Estimating training savings would require a matched run from scratch.

All tests use simulation. A physical G1 would require calibrated cameras and a way to mask the robot in depth images. Foot clearance and directional speed would test whether the gait transfers to real steps.
A velocity-conditioned motion generator and tracker~\citep{gti2026} offers a comparison for the slow walk. At matched speeds without pushes, stops before the first riser would distinguish failure to approach from failure to climb.
\section{Conclusion}

SeeBFM climbs simulated stairs with the same prompts that BFM-Zero uses on flat ground. The scan lets the policy adjust its steps as the terrain changes. Sustaining the requested walk remains difficult. With centered prompts and no perturbations, the fast walk completed all $114$ ascents. The slow walk stopped short in $80$ of $109$ trials.

\clearpage
\appendices
\section{Training and inference details}\label{app:training}

\subsection{Motion data and sampling}

We use BFM-Zero's G1 motions for LAFAN1~\citep{bfmzeroICLR2026,lafan2020}, NVIDIA's retargets for BONES-SEED~\citep{bonesseed}, and Zhao's G1 release of \href{https://huggingface.co/datasets/fleaven/Retargeted_AMASS_for_robotics/blob/main/g1/amass.bib}{AMASS}~\citep{amass2019,amassg1}. OmniRetarget~\citep{omniretarget2025} and GRAIL~\citep{grailCoRL2026} provide G1 motions with terrain. We apply Unified Motion Retargeting~\citep{umr2026} to PARC characters~\citep{parc2025} and EgoHTR's SMPL-X motions~\citep{egohtr2026,smplx2019}. Figures~\ref{fig:hero}, \ref{fig:pipeline}, and~\ref{fig:student} use LAFAN1, GRAIL, PARC, and BONES-SEED.

We keep variants of each motion or scene together. We reserve five of $55$ EgoHTR sequences from four sites and about $1\%$ of the groups from other sources. All $40$ LAFAN1 takes remain in training. We place the $216{,}837$ training and $2{,}208$ validation clips on a fixed map of stairs, boxes, seats, and uneven ground.

We sample by duration within two groups, flat ground and terrain. Terrain receives $40\%$ of the initial weight for $20.5\%$ of the hours. BFM-Zero's sampler~\citep{bfmzeroICLR2026} favors large tracking errors, raising terrain's share to about $53\%$ in a pilot run.

\subsection{Terrain observations and initialization}

The teacher casts $598$ noiseless vertical rays on two grids aligned with torso heading. A coarse grid ($13\times25$ at $0.10$\,m) covers the approach to a step. A fine grid ($13\times21$ at $0.05$\,m) resolves its edge from $0.3$\,m behind to $0.7$\,m ahead and $0.3$\,m to either side. Each ray returns torso height minus surface height, clipped to $[-1,3]$\,m, or $3$\,m for a miss. For pelvis height, we average valid ground heights on a separate $5\times5$ grid below the pelvis ($0.10$\,m spacing). We use zero ground height if all rays miss.

Each encoder $e$ uses one convolutional network per grid. We batch-normalize heights and map the two $64$-dimensional outputs to $128$ features. The actor branches for $o$ and $(o,z)$ share an encoder, as do the networks in each forward or critic pair. Projections are separate. For sample loss $\mathcal L$, Eq.~\eqref{eq:pathway} gives
\[
  \nabla_W\mathcal L=(\nabla_h\mathcal L)e(\sigma)^\top,\qquad
  \nabla_{e(\sigma)}\mathcal L=W^\top\nabla_h\mathcal L.
\]
The projection can update immediately. Gradients reach $e$ only after $W$ changes.

\subsection{Forward-backward learning}

We fit Eq.~\eqref{eq:fbscan} by temporal differences~\citep{touati2021fb,fbcpr2025}. We draw $(s,\sigma,a,s',\sigma')$ from replay and independently sample $y\sim\rho$. Primes denote the next step. For observation $o'$ we draw $a'\sim\pi_z(\cdot\mid o',\sigma')$. The forward networks and critics also receive the previous action and actor history.

Write $F_k=F_k(s,\sigma,a,z)$ for network $k\in\{1,2\}$. Let $\widehat F'$ be the mean of the two target networks at $(s',\sigma',a',z)$ and $\widehat B$ the target backward network. We fix the target $G(y)=\gamma\,(\widehat F')^\top\widehat B(y)$ during each update and set it to zero on terminal transitions. Up to constants, we minimize
\begin{equation}
\begin{split}
  \mathcal L_{\mathrm{FB}}
  ={}&\sum_{k=1}^2\mathbb E\Bigl[
    \tfrac12\bigl(F_k^\top B(y)-G(y)\bigr)^2
    -F_k^\top B(s')\Bigr]\\
  &+\lambda_\perp\mathcal L_\perp(B).
\end{split}
  \label{eq:fbloss}
\end{equation}
The linear term counts the next state with unit weight (Eq.~\eqref{eq:occupancy}). The squared term fits later visits using $y$ from other transitions in the minibatch.

We set $\lambda_\perp=100$ for the FB-CPR penalty $\mathcal L_\perp$~\citep{fbcpr2025}. For independent $y,\tilde y\sim\rho$, let
$C=\mathbb E_\rho[B(y)B(y)^\top]$. The regularizer satisfies
\[
\begin{aligned}
  \mathcal L_\perp(B)
  &=\tfrac12\mathbb E[(B(y)^\top B(\tilde y))^2]
      -\mathbb E[\|B(y)\|_2^2]\\
  &=\tfrac12\|C-I_{256}\|_{\mathrm F}^2-128.
\end{aligned}
\]
Here $I_{256}$ is the identity and $\|\cdot\|_{\mathrm F}$ the Frobenius norm. Independence gives the second line. Even $C=I_{256}$ permits a nonzero mean, which motivates Eq.~\eqref{eq:centered}.

\subsection{Motion discriminator and actor}

The discriminator $D$ estimates the probability that a sample comes from an expert~\citep{fbcpr2025}. For each eight-frame expert window $\tau$, we use $z_\tau=P(\tfrac18\sum_{s\in\tau}B(s))$. Tracking at test time uses only the next state. For expert data $\mathcal M$ and replay data $\mathcal R$ with their original rollout prompts, we minimize
\begin{equation}
\begin{split}
  \mathcal L_D={}&-\mathbb E_{\mathcal M}[\log D(s,\sigma,z_\tau)]\\
  &-\mathbb E_{\mathcal R}[\log(1-D(s,\sigma,z))]
       +\lambda_{\mathrm{gp}}\mathcal L_{\mathrm{gp}}.
\end{split}
  \label{eq:disc}
\end{equation}
The gradient penalty $\mathcal L_{\mathrm{gp}}$ (weight $\lambda_{\mathrm{gp}}=10$) measures the mean squared deviation of the logit gradient norm from one on interpolated expert and policy inputs.

Each critic pair predicts a discounted return from $(s,\sigma,a,z)$ by temporal differences. We take the lower estimate $Q_D$ for the discriminator reward $\log[D/(1-D)]$ and $Q_R$ for $R_{\rm aux}$, which penalizes action changes, joint limits, unwanted contacts, foot orientation, ankle roll, and slipping. With $Q_F=\min_k F_k^\top z$, the actor maximizes
\begin{equation}
  \mathbb E_{a\sim\pi_z(\cdot\mid o,\sigma)}
  [Q_F+c_Q(\lambda_D Q_D+\lambda_R Q_R)].
  \label{eq:actor}
\end{equation}
We use weights $\lambda_D=0.05$ and $\lambda_R=0.02$. We scale both terms by $c_Q$, the batch mean of $|Q_F|$, which we hold fixed during differentiation.

\begin{figure*}[tp]
  \centering
  \includegraphics[width=\textwidth]{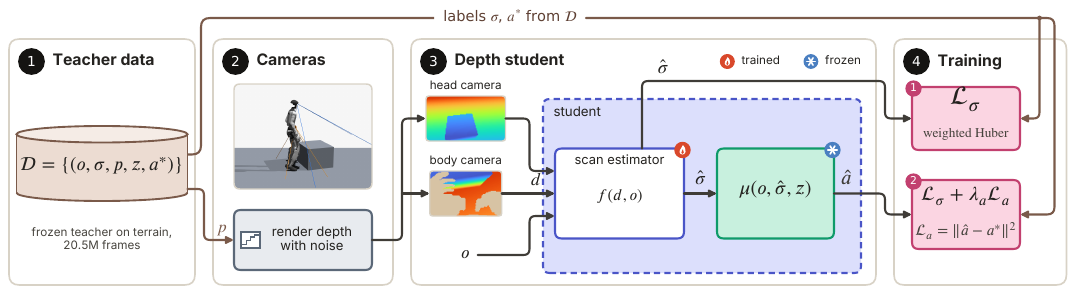}
  \caption{Training the scan estimator $f$. Teacher examples $\mathcal D$ supply observations $o$, link poses $p$, true scans $\sigma$, and noise-free actions $a^*$. We render depth $d$ from $p$. We show clean views of GRAIL stairs~\citep{grailCoRL2026} and add noise during training. We first fit heights with loss $\mathcal L_\sigma$. For frames with reward prompts $z$, we then add the weighted action loss $\lambda_a\mathcal L_a$. The frozen actor $\mu$ uses the clipped scan to predict $\hat a$. We average the squared error over joints and reward-prompt frames.}
  \label{fig:student}
\end{figure*}

\subsection{Optimization}

We load the \href{https://huggingface.co/LeCAR-Lab/BFM-Zero/tree/62b4206d68e026de5e5dc7efb1529bccfb95164c/new_model_for_training_code_inference}{BFM-Zero training checkpoint}~\citep{bfmzeroICLR2026} with fresh Adam states. We simulate at $200$\,Hz and act at $50$\,Hz with Gaussian noise (standard deviation $0.05$) before clipping. After $10{,}240$ random-action transitions, we run $16$ updates per step across $1{,}024$ environments (batch size $1{,}024$, $\gamma=0.98$). We recompute scans from stored torso poses. Each update moves target weights toward current weights by $1\%$ for $F,B$ and $0.5\%$ for the critics.

For updates outside the discriminator, we replace the rollout prompt with probability $0.8$. We draw replacements from expert windows ($60\%$), replay goals ($20\%$), or uniformly on the sphere ($20\%$). During collection, we refresh prompts every $100$ steps from recent training prompts or sample uniformly if none are available. Every $250$ steps, we draw $512$ environment indices with replacement for tracking. In those environments we project the mean embedding of up to eight upcoming reference states at each step.

Base learning rates are $10^{-5}$ for $B,D$ and $3\times10^{-4}$ elsewhere. Pretrained weights use $30\%$ of this rate in $B$ and $60\%$ elsewhere. New weights use the full rate. From $19.2$ to $27.2$ million steps, we reduce rates to $5\%$ in six equal decrements $1.6$ million steps apart. We stop at $28.8$ million steps for seeds $4728$, $1$, and $2$.

\subsection{Estimating the scan from depth}

We collect $20.5$ million frames from one teacher (seed $4728$, Fig.~\ref{fig:student}). Half the robots track motion clips. The rest draw one of $22$ centered prompts every $100$ steps. Following \citet{gti2026}, we use a lower camera to see near the feet. We simulate a D435i on the head ($106\times60$ pixels) and a ZED X Mini on the lower torso ($96\times60$). We model self-occlusion, depth noise, latency, dropped frames, and per-robot calibration errors.

For each camera we transform points into a gravity-aligned frame using the torso orientation at capture. A convolutional encoder reads depth, validity masks, and 3D points. We bin points onto the scan grids, excluding robot pixels with the simulator's body mask during training and evaluation. A $512$-unit gated recurrent unit combines image features, the partial scan, its mask, and proprioceptive history. We predict corrections to measured heights and absolute scan values elsewhere.

For batch frame $i$ and ray $j$, let $m_{ij}$ weight visibility and $\ell_\delta$ be the Huber loss with transition at $\delta=5$\,cm. We first train for six epochs on the weighted scan loss
\begin{equation}
  \mathcal L_\sigma=
  \frac{\sum_{i,j}m_{ij}\,\ell_\delta(\hat\sigma_{ij}-\sigma_{ij})}
       {\sum_{i,j}m_{ij}}.
  \label{eq:scanloss}
\end{equation}
We use $m_{ij}=1$ if either clean camera view shows the ground point at a lag of $0$, $5$, $10$, $20$, $35$, $50$, $75$, or $100$ steps. A weight of $0.1$ elsewhere still rewards accurate predictions outside the recent field of view.

For three more epochs we minimize $\mathcal L_\sigma+\lambda_a\mathcal L_a$. The action loss uses the subset $\mathcal I_r$ of frames with reward prompts. We clip the estimated scan to $[-1,3]$\,m to obtain $\tilde\sigma_i$. We compare the actor output $\hat a_i=\mu(o_i,\tilde\sigma_i,z_i)$ with the teacher's noise-free action $a_i^*$ over all $29$ joints.
\[
  \mathcal L_a=\frac{1}{29|\mathcal I_r|}
  \sum_{i\in\mathcal I_r}\|\hat a_i-a_i^*\|_2^2.
\]
We fix $\lambda_a$ to balance mean losses in the first round. Gradients pass through the frozen actor to $f$. Both stages use Adam on $50$-step sequences from $512$ robots. The learning rate is $3\times10^{-4}$ in the first stage and follows a cosine schedule from $3\times10^{-4}$
to $3\times10^{-5}$ in the second.
\section{Reward and goal inference}
\label{app:prompts}

\subsection{Reference states and rewards}

We run BFM-Zero's inference code~\citep{bfmzeroCode2026} on $256$ of its $1{,}024$ replay environments selected with a fixed seed. We sample valid rows uniformly with replacement for all updated encoders, reusing four draws across checkpoints and centering conditions. In each row, the pose scored in MuJoCo for $r_i$ is one control step ahead of $s_i$. This pairing also distinguishes Eq.~\eqref{eq:centered} from Eq.~\eqref{eq:value}.

Walking rewards score posture and the motion of the combined center of mass of the torso and arms. We measure direction relative to pelvis heading. Speed earns full credit within $10\%$ of target. For the raised-arm walk, each wrist must reach $1$\,m above ground for full credit. Turning rewards an upright posture and positive rotation about the torso's vertical axis, with full rotation credit from $5$ to $10$\,rad/s. We measure motion at the pelvis for all tasks (Section~\ref{sec:eval}). The sixteen additional rewards cover rightward walking and fifteen combinations of direction and arm height.

\subsection{Common component of reward prompts}

For one draw, write $B_i=B(s_i)$ and $\bar r_w=\sum_i w_i r_i$. The uncentered sum decomposes as
\begin{equation}
 \sum_i w_i r_i B_i
 =\sum_i w_i r_i(B_i-\bar B)+\bar r_w\bar B .
 \label{eq:split}
\end{equation}
The last term points along the same axis for every reward on that draw. Its size depends on both the reward and the distribution of reference states. In one checkpoint, $\|\bar B\|_2$ is $1.0$ on SeeBFM's own replay buffer and $4.4$ on BFM-Zero's, compared with $16$ for each embedding. For the $0.7$\,m/s forward reward on BFM-Zero's buffer, centering reduces the cosine similarity of the prompt to $\bar B$ from $0.86$ to $0.33$.

\begin{figure}[t]
  \centering
  \includegraphics[width=\columnwidth]{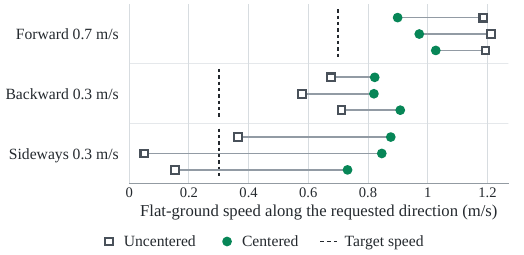}
  \caption{Effect of centering on flat-ground speed. Each line connects two prompts for the same policy and reward on BFM-Zero's replay states. Within each group, the training seeds are $4728$, $1$, and $2$ from top to bottom. Centering raises backward and sideways speeds in all three seeds. Both speeds then exceed their targets.}
  \label{fig:centering}
\end{figure}

We vary prompt inference at fixed policy weights (Table~\ref{tab:states}). On SeeBFM's buffer, we sample a trajectory uniformly and then a step within it, as in training. We score pelvis height relative to terrain. Switching buffers also changes the sampling distribution.

\begin{table}[t]
  \centering
  \caption{SeeBFM prompts with perturbations, three seeds. We average crossing rates on ascents and boxes. We count seeds matching or exceeding BFM-Zero's flat-ground reward on at least four of six tasks. Bold marks the highest crossing rates and lowest speed error.}
  \label{tab:states}
  \small
  \setlength{\tabcolsep}{2pt}
  \begin{tabular*}{\columnwidth}{@{\extracolsep{\fill}}lcrrrrr@{}}
    \toprule
    & & \multicolumn{2}{c}{Crossings (\%)} & \multicolumn{3}{c@{}}{Flat ground} \\
    \cmidrule(lr){3-4}\cmidrule(l){5-7}
    Buffer & Centered & 6 tasks & 16 tasks & Ratio & Seeds & Error (m/s) \\
    \midrule
    \multicolumn{2}{@{}l}{Original prompts} & 37.2 & 16.1 & 1.00 & 3 & \textbf{0.275} \\
    \midrule
    BFM-Zero & No  & 34.1 & 18.7 & 0.72 & 1 & 0.285 \\
    BFM-Zero & Yes & \textbf{47.7} & \textbf{23.9} & 1.00 & 3 & 0.361 \\
    \addlinespace[2pt]
    SeeBFM & No  & 36.7 & 18.9 & 1.00 & 3 & 0.519 \\
    SeeBFM & Yes & 37.8 & 15.9 & 1.00 & 0 & 0.579 \\
    \bottomrule
  \end{tabular*}
\end{table}

For target speed $v_{\rm target}$, we average $\min\{1,\bar v_{\rm flat}/v_{\rm target}\}$ over fast forward, backward, and sideways walking. The ratio column gives the lowest seed average. The cap hides overshoot (Fig.~\ref{fig:centering}), so we also report mean absolute speed error over four walks and three seeds.

On the six main tasks, centering raises crossings from $34.1\%$ to $47.7\%$ on BFM-Zero's buffer and from $36.7\%$ to $37.8\%$ on SeeBFM's. The smaller gain on SeeBFM's buffer is consistent with its smaller mean embedding (Eq.~\eqref{eq:split}).

On states sampled from motion clips, the embedding mean has norm $5.8$--$6.0$. Centering restores the three requested directions, but the six-task crossing rate is only $29$--$31\%$.

\subsection{Goal poses}

We use the $21$ LAFAN1 poses selected by BFM-Zero's authors~\citep{bfmzeroICLR2026,lafan2020}. For BFM-Zero the goal prompt is $P(B(g))$. For SeeBFM and the control trained without a scan we use $P(B(g)-\mu_B)$. We compute the direction of $\mu_B$ from the average of the four draw means in Eq.~\eqref{eq:centered} and its magnitude from the average of their norms. Appendix~\ref{app:tracking} reports the goal results and a check without centering.
\section{Traversal protocols and additional comparisons}
\label{app:traversal}

\subsection{Trial and step statistics}

Each Isaac Lab run uses $4{,}096$ robots. After a $4$\,s warm-up, we take each robot's first episode starting within $30$\,s. We add $1.7$\,m to half the nominal platform width ($1.2$\,m) to set the $2.3$\,m threshold. We keep it fixed even where fitting whole steps narrows the platform to about $0.96$\,m. Crossing does not require a fixed heading. In the flat trials of Fig.~\ref{fig:samewhat}, SeeBFM turns a median of $77^\circ$ in $10$\,s.

In Isaac Lab, a non-foot link must experience a net contact force above $1$\,N within $0.25$\,m of the ground. In MJLab we apply the same force threshold to terrain contacts. Both tests require five consecutive steps. We start counting falls after $50$ steps.

\begin{table}[t]
  \centering
  \caption{SeeBFM stair ascents with centered prompts over three seeds. Sampling prompts gives unequal trial counts. Bold marks the most common outcome per row and condition.}
  \label{tab:byreward}
  \small
  \setlength{\tabcolsep}{3.2pt}
  \begin{tabular*}{\columnwidth}{@{\extracolsep{\fill}}lrrrrrr@{}}
    \toprule
    & \multicolumn{3}{c}{Perturbations on} & \multicolumn{3}{c@{}}{Perturbations off} \\
    \cmidrule(lr){2-4}\cmidrule(l){5-7}
    Reward & Cross & Short & Fall & Cross & Short & Fall \\
    \midrule
    Forward $0.7$\,m/s & \textbf{108} & 0 & 2 & \textbf{114} & 0 & 0 \\
    Forward $0.3$\,m/s & \textbf{117} & 0 & 1 & 29 & \textbf{80} & 0 \\
    Backward & 0 & 52 & \textbf{53} & 0 & \textbf{106} & 0 \\
    Sideways & \textbf{57} & 34 & 9 & 5 & \textbf{103} & 4 \\
    Arms raised & \textbf{86} & 29 & 1 & 39 & \textbf{89} & 0 \\
    Turn & 1 & \textbf{116} & 12 & 0 & \textbf{109} & 0 \\
    \midrule
    All six & \textbf{369} & 231 & 78 & 187 & \textbf{487} & 4 \\
    \bottomrule
  \end{tabular*}
\end{table}

A turn can succeed in place, but a backward walk should make progress. SeeBFM never completes a backward ascent (Table~\ref{tab:byreward}). With perturbations it falls in $53$ of $105$ attempts. Without them it stops short in all $106$ and retains only $5.2\%$ of flat-ground speed averaged over ascents and descents.

\begin{figure}[t]
  \centering
  \includegraphics[width=\columnwidth]{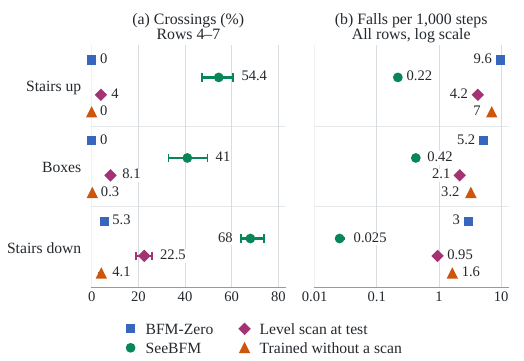}
  \caption{Six rewards with perturbations enabled. (a) Crossings on difficulty rows $4$--$7$. (b) Falls per $1{,}000$ control steps on all ten rows, on a log scale. Points and lines show means and ranges over three training seeds. BFM-Zero uses one released checkpoint. Some ranges are narrower than the symbols. We use only the first eligible trial per robot in (a) and include repeated episodes in (b).}
  \label{fig:controls}
\end{figure}

Trial outcomes use the starting terrain. For falls per $1{,}000$ steps (Fig.~\ref{fig:controls}) and speed (Eq.~\eqref{eq:kappa}), we group steps by the surface under the pelvis over $30$\,s, including repeat episodes on all rows. Policies can spend different amounts of time on each surface.

\subsection{First-riser clearance and perturbations}

For the trials in Fig.~\ref{fig:samewhat}, we locate the first rise above $3$\,cm along the initial heading. We subtract each ankle link's standing height to estimate foot height. Until a fall or trial end, we keep samples within $5$\,cm of the edge along that heading. For each robot with samples, we take the minimum clearance over both feet relative to the upper surface. We report the median across robots. Positive clearance at the ankle does not rule out a toe strike.

Under the fast forward reward, BFM-Zero's median time to first fall on ascents is $1.36$\,s. For flat-ground speed in Section~\ref{sec:results}, we take the median within each trial after the first second, then the median across trials.

We test pushes and noise separately on all ten rows with one checkpoint and one evaluation seed. The slow forward walk crosses $39.2\%$ of ascents without perturbations, $68.8\%$ with observation noise alone, $88.8\%$ with pushes alone, and $91.7\%$ with all perturbations. Across all six rewards, the ascent fall rate rises from $1.0\%$ without perturbations to $16.9\%$ with pushes alone. Pushes can carry the robot past an edge and can also cause falls. The higher crossing rate alone would overstate the robot's ability to sustain the walk unaided.

\subsection{Action scores at matched body states}

\begin{figure}[t]
  \centering
  \includegraphics[width=\columnwidth]{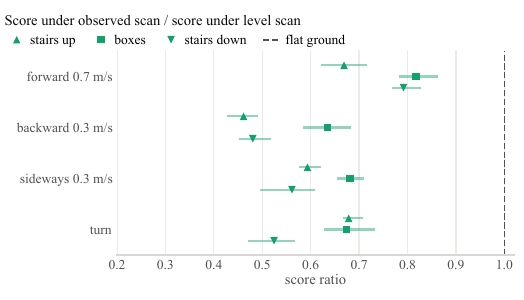}
  \caption{Effect of the scan on the actor and forward network together. For each of $80$ robots per terrain and prompt, we divide the time-averaged score under the observed scan by the corresponding score under a level scan. Points show the mean of these ratios and bars span the interquartile range.}
  \label{fig:scanprobe}
\end{figure}

A level scan can change the states the robot visits. We replay the same observations and histories from one checkpoint for fast forward walking, backward walking, sideways walking, and turning. We sample at $10$\,Hz from $0.5$\,s until termination or $8$\,s. For each scan $\sigma$, we recompute the noise-free action $\mu(o,\sigma,z)$ and the score
\[
  \tfrac12\sum_{k=1}^2 F_k(s,\sigma,\mu(o,\sigma,z),z)^\top z .
\]
Here we average both estimates. Training uses their minimum (Eq.~\eqref{eq:actor}). The mean ratio of scores with observed and level scans ranges from $0.46$ to $0.82$ on stairs and boxes (Fig.~\ref{fig:scanprobe}). The scans coincide on flat ground. Both the action and its score can change. The ratio measures their joint sensitivity to the scan. It cannot tell us how accurately $F$ predicts returns.

\subsection{Visibility and depth estimation}

\begin{figure}[t]
  \centering
  \includegraphics[width=\columnwidth]{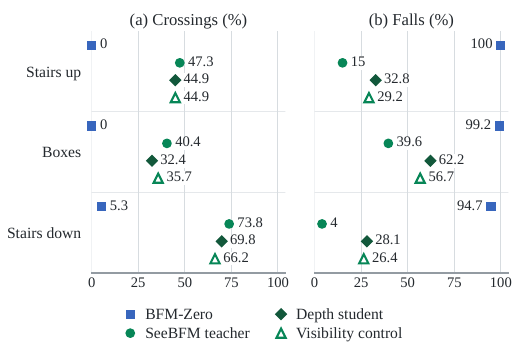}
  \caption{Crossings and falls on rows $4$--$7$ for six rewards with perturbations enabled. We average over six evaluation seeds for each of three depth estimators trained for the same actor. The visibility control uses three evaluation seeds. The teacher and BFM-Zero each use one.}
  \label{fig:studentfalls}
\end{figure}

We compare all three students with their teacher (seed $4728$, Fig.~\ref{fig:studentfalls}). On flat ground, mean per-step reward for each prompt differs from the teacher's by at most $0.014$. On descents, $94.0\%$ of attempts reach the distance threshold. In $24.1\%$ of all attempts the robot reaches it and then falls.

\begin{figure}[t]
  \centering
  \includegraphics[width=\columnwidth]{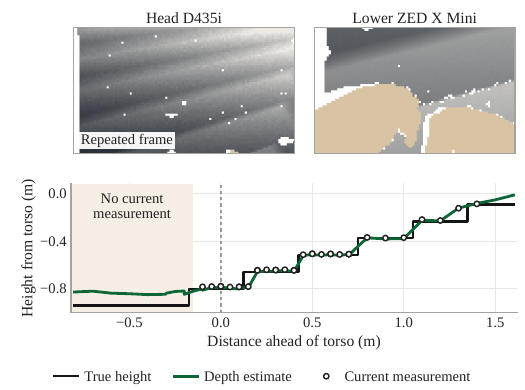}
  \caption{Depth images and terrain along the centerline $1.14$\,s into one ascent. After a dropped frame, the head camera repeats the previous image. White pixels have no return. Tan pixels mark the legs. The shaded region has no measurement in the displayed frames. The recurrent estimator can also use earlier views.}
  \label{fig:studentview}
\end{figure}

At four instants in one ascent (Fig.~\ref{fig:studentview}), mean absolute height error ranges from $1.6$ to $2.8$\,cm on rays with current measurements. On the coarse grid behind the torso it ranges from $6.8$ to $9.9$\,cm. For the visibility control, we apply the two-second visibility test in Appendix~\ref{app:training} and fill unseen points with the central ray's height. This control yields fall rates of $29.2\%$, $56.7\%$, and $26.4\%$ on ascents, boxes, and descents, respectively, compared with $32.8\%$, $62.2\%$, and $28.1\%$ for the student.

Adding the action loss reduces the sum of fall rates over the three terrains in each training seed. The largest change is on descents, where falls decrease from $32.5\%$ to $28.1\%$. In a separate test without the action loss, we adapt DAgger~\citep{ross2011dagger} to scan prediction. We label student rollouts with simulator heights and refit on all accumulated examples. Three rounds reduce falls on descents from $32.6\%$ to $29.5\%$ for one training seed.

\subsection{P-BFM and explicit root instructions}

P-BFM's authors report $192$ million steps on the G1~\citep{pbfm2026}. We test their demo actor and backward encoder from a resumed run at $364.8$ million steps~\citep{pbfmDemo2026}. We apply their inference rule to $100{,}000$ transitions from our own run with one GPU, gradient accumulation, and one replay buffer. Replacing the unavailable original buffer can change the prompts.

For walking, we specify the initial heading and a velocity in the robot's yaw frame. For the prompt alone, we zero the heading input and disable the velocity validity flag. A valid zero-velocity target would request a stop~\citep{pbfm2026}. We hold weights and prompts fixed. For the demo's $0.8$\,m/s forward preset with arms spread~\citep{pbfmDemo2026}, adding both targets raises ascent crossings from $0\%$ to $95.8\%$.

For P-BFM we use four rounds of $1{,}024$ robots per evaluation seed. We measure speed until the first fall by starting terrain, projecting each new velocity onto the preceding heading. For Table~\ref{tab:pbfm}, we run SeeBFM at evaluation seed zero with perturbations off and clean depth. P-BFM uses depth history from one torso camera. All cameras face forward.

\begin{figure*}[t]
  \centering
  \includegraphics[width=\textwidth]{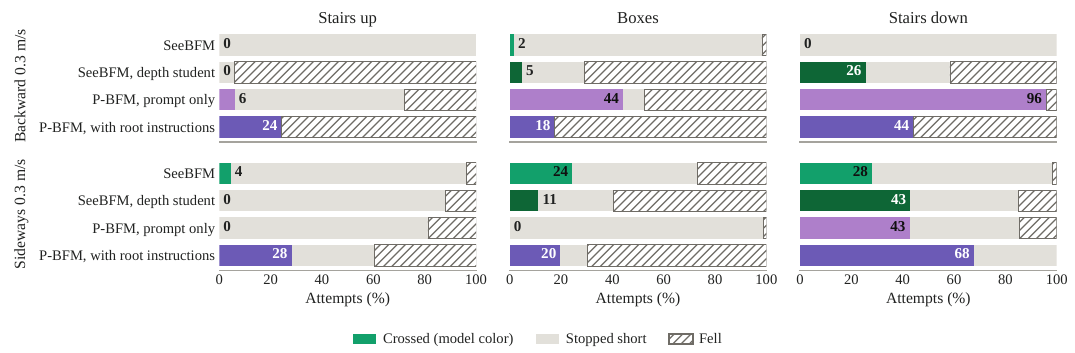}
  \caption{Backward and sideways walking without perturbations on difficulty rows $4$--$7$. Numbers give the percentage of attempts that cross. Gray marks attempts that stop short. Hatching marks falls. Within P-BFM we hold the prompt fixed and add both a heading and a planar velocity target.}
  \label{fig:pbfmdirections}
\end{figure*}

With instructions, P-BFM retains $101\%$ of its flat-ground backward speed and $57\%$ of its sideways speed, averaged over ascents, descents, and boxes. It crosses more often than the SeeBFM teacher on stairs for both directions (Fig.~\ref{fig:pbfmdirections}). The cost depends on direction. During backward descents, P-BFM with instructions crosses $44\%$ of attempts and falls in the remaining $56\%$. The teacher stops short in all $100$ attempts.

We also added root instructions to the SeeBFM actor through zero-initialized projections and trained two additional critics for heading and velocity. After $9.6$ million further steps in one seed, flat-ground yaw rate under the fast forward reward fell from $0.18$ to $0.06$\,rad/s. Backward and sideways crossing rates on stairs and boxes increased by $6.1$ and $5.1$ percentage points, respectively. Given these modest gains in one seed, we kept the reward prompt as the only task input for the walking tests.

\subsection{Stronger pushes and gaps}

In a separate test, we apply a single $1.0$\,m/s horizontal push in a random direction $2$--$6$\,s after the episode starts. We disable other perturbations. We pool all rows and six prompts. P-BFM receives root targets only for the four walks. We count falls within $2$\,s of the push. On ascents, boxes, and descents, the rates are $8.1\%$, $5.3\%$, and $0.5\%$ for the teacher and $11.0\%$, $6.5\%$, and $0.3\%$ for P-BFM with instructions.

\begin{figure}[t]
  \centering
  \includegraphics[width=\columnwidth]{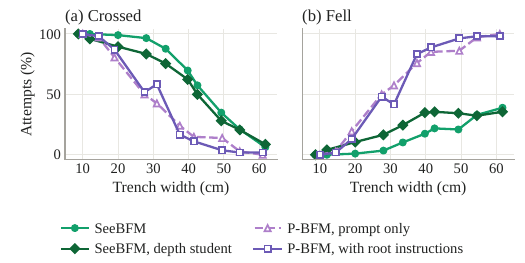}
  \caption{Effect of trench width for the $0.7$\,m/s forward reward. The trench is $1$\,m deep and evaluation perturbations are disabled. Panels show the percentage of attempts that (a) cross or (b) fall. The remaining attempts stop short.}
  \label{fig:pbfmgaps}
\end{figure}

We surround the platform with a trench (Fig.~\ref{fig:pbfmgaps}). All four conditions cross the narrowest trenches. We plot the midpoint of each Isaac Lab width range and the measured MJLab width. These differ by at most $2.5$\,cm at each level. For the fast forward reward on rows $3$--$7$ spanning approximately $0.28$--$0.50$\,m, the teacher crosses $71.5\%$ of attempts and the student crosses $61.2\%$. P-BFM crosses $28.3\%$ with instructions and $29.1\%$ without them. On the widest trenches, SeeBFM often stops short. With the slow forward reward it stops before almost every trench at least $0.28$\,m wide, while P-BFM frequently falls. SeeBFM did not train on trenches. They are absent from P-BFM's seven reported terrain families~\citep{pbfm2026}. We do not know the resumed run's terrain distribution.

On the separate course in Fig.~\ref{fig:hero}, we selected successful trials with few stops and little drift. In eight of $64$ trials starting before the boxes, the robot crossed both the boxes and the $0.30$\,m trench. It approached the trench in motion. It never crossed from a standing start just before the trench ($0/64$).
\section{Motion tracking and goal reaching}
\label{app:tracking}

\subsection{Joint motion and vertical progress}

We test $1{,}769$ flat-ground and $439$ terrain clips. Each policy starts in the reference pose and encodes the next reference state at each step. We use BFM-Zero's tracking code~\citep{bfmzeroCode2026} to compute earth mover's distance (EMD) between joint-angle distributions. We give each frame equal mass and use Euclidean distance between joint-angle vectors in radians. EMD ignores timing and global position.

With ground-relative pelvis height throughout training, mean EMD falls from $1.39$ to about $1.12$ on terrain and from $0.93$ to $0.67$--$0.68$ on flat ground. We average the difference between terrain and flat-ground EMD over the last four evaluations. Across seeds, this gap is $0.433$--$0.469$ for SeeBFM and $0.444$--$0.478$ for the no-scan control.

A low EMD can hide a failure to climb. For a sequence $H$ of world-frame pelvis heights $H_t$, define peak rise as $\Delta(H)=\max_t H_t-H_0$. We test references $H^{\rm ref}$ with at least $0.10$\,m of rise. A trial passes if
\[
  \Delta(H)\geq \tfrac12\Delta(H^{\mathrm{ref}}).
\]
This test credits partial climbs even if the robot later falls. We have height traces for $415$ of $439$ clips, including $257$ ascents. Pooled over seeds, SeeBFM passes $25.4\%$ of ascents, the no-scan control $17.5\%$, and BFM-Zero $15.2\%$. In a separate single-seed test on all $439$ clips, their EMDs are $1.10$, $1.19$, and $1.51$, respectively. Here BFM-Zero uses its native root height.

In our test, the \href{https://github.com/Mondo-Robotics/PMT\#pretrained-policies}{released Perceptive BFM trackers}~\citep{perceptivebfm2026} pass $4.3$--$6.6\%$ of these ascents across vision and sensorless checkpoints with and without pushes. The vision tracker normally adapts a flat-ground motion to terrain. Our references already include the changes in height.

\subsection{Possible sources of the terrain tracking gap}

\textbf{Exposure to each motion.}
We estimate that the discriminator samples each training frame about seven times, compared with about $7{,}900$ times for BFM-Zero's $2.4$\,h of LAFAN1. Yet mean errors on training and held-out clips are similar. In pilot runs, changing the sampler, learning rate, update budget, or capacity of $B$ did little to narrow the gap.

\textbf{Demonstration quality.}
Of $439$ terrain clips, we checked $412$ and flagged $86$ for joint-limit violations, implausible contacts, or unsupported poses. Removing flagged clips widened the gap in every seed, to $0.461$--$0.506$. Of the $44$ clips with the largest errors, $37$ are short parkour motions from PARC~\citep{parc2025}. They pass the kinematic checks, but feasibility on the G1 remains open.

\textbf{Terrain in the backward network.}
At $9.6$ million steps in one seed, feeding the scan to $B$ at its input or at a hidden layer increased terrain EMD from $1.14$ to $1.31$. The squared term in Eq.~\eqref{eq:fbloss} rose by $12$--$30\%$. Its scale can change with the representation, so we use tracking error to compare these variants. We kept the body-only input to $B$. It also lets us encode targets without a terrain map.

\subsection{Direction bias in demonstrations and predicted rewards}

The backward walk often stops short (Table~\ref{tab:byreward}). To check whether the demonstrations favor forward motion, we sample planar root velocity at $10$\,Hz in the torso's heading frame. At speeds above $0.15$\,m/s, we count motion within $45^\circ$ of straight ahead as forward and within $45^\circ$ of straight back as backward. The rest is sideways. On terrain, forward, backward, and sideways motion account for $86.0\%$, $3.4\%$, and $10.5\%$ of moving time. The corresponding shares on flat ground are $51.1\%$, $16.6\%$, and $32.3\%$. This leaves only $2.0$\,h of backward and $6.1$\,h of sideways travel on terrain.

If the discriminator favors common motions, its reward may fall most for backward walking. We test the four prompts in Fig.~\ref{fig:scanprobe} with one training seed. We score each rollout from $0.5$\,s until a fall or $8$\,s. We weight ascents, descents, and boxes equally. Relative to flat ground, the reward drops by $3.7$ flat-ground standard deviations for backward walking, $2.4$ for sideways walking, and $1.6$ for fast forward walking. Substituting a level scan at the same states restores about a quarter of the backward and sideways losses. BFM-Zero's discriminator sees no scan, yet its reward on its own rollouts drops by $2.4$ and $1.8$ standard deviations for the same two walks.

The critic $Q_D$ predicts the discounted sum of discriminator rewards. To measure its sensitivity to terrain, we hold the action fixed at $\mu(o,\sigma,z)$ and change only the scan supplied to $Q_D$. We divide the mean gain under a level scan by the mean deficit relative to flat ground. The level scan restores $67$--$78\%$ of the predicted return deficit across the four prompts. The critic can therefore assign a lower value to the same action on uneven ground. This comparison alone cannot explain why the actor stops.

\textbf{Adding demonstrations.}
We mapped flat-ground backward and sideways footsteps onto stairs and boxes and solved for joint angles by inverse kinematics. After checking foot placement, penetration, joint limits, and speeds, we tested $29{,}550$ clips on their assigned terrain with SeeBFM (seed $4728$). We required EMD at or below $0.998$\,rad, the median for the original terrain clips. We rejected trials in which the pelvis dropped more than $0.25$\,m below the reference. We measured both heights from the local ground. These checks retained $18{,}256$ clips ($33.6$\,h).

Neither check requires upward progress. In a separate test we applied the rise criterion to world-frame torso height. SeeBFM passed $0$ of $96$ backward and $1$ of $93$ sideways ascents sampled from the retained clips. It passed $10$ of $70$ forward ascents generated by GRAIL~\citep{grailCoRL2026}.

We held out $1{,}868$ retargeted clips by source motion and added the remaining $16{,}388$ ($30.2$\,h) to training. Backward and sideways travel now accounted for $15.3\%$ and $22.8\%$ of moving time on terrain. Starting from BFM-Zero, we trained two seeds for $28.8$ million steps each. On held-out retargeted clips, mean EMD fell from $0.835$ to $0.769$ and from $0.849$ to $0.768$. Under the backward reward, speed on descents rose from $0.082$ to $0.302$\,m/s and from $0.062$ to $0.399$\,m/s. Sideways speed fell on stairs and boxes and changed little on flat ground. The extra clips improved imitation on similar motions but gave no consistent gain in directional speed.

\subsection{Goal accuracy and falls}

\begin{table}[t]
  \centering
  \caption{Goal reaching with perturbations. We average median errors and fall rates over three seeds for SeeBFM and the no-scan control. The level scan and BFM-Zero each use one checkpoint. Bold marks column minima.}
  \label{tab:goal}
  \small
  \setlength{\tabcolsep}{2pt}
  \begin{tabular*}{\columnwidth}{@{\extracolsep{\fill}}lrrrrrrrr@{}}
    \toprule
    & \multicolumn{4}{c}{Pose error (mm)} & \multicolumn{4}{c@{}}{Falls (\%)} \\
    \cmidrule(lr){2-5}\cmidrule(l){6-9}
    Policy & Flat & Up & Boxes & Down & Flat & Up & Boxes & Down \\
    \midrule
    BFM-Zero & \textbf{59} & \textbf{78} & \textbf{87} & \textbf{90} & 24 & 77 & 67 & 60 \\
    SeeBFM & 79 & 115 & 106 & 103 & 24 & \textbf{30} & \textbf{36} & \textbf{25} \\
    Level scan at test & 79 & 91 & 102 & 106 & \textbf{23} & 68 & 60 & 42 \\
    No scan in training & 90 & 103 & 108 & 113 & 25 & 71 & 56 & 56 \\
    \bottomrule
  \end{tabular*}
\end{table}

We hold each of the $21$ goal prompts (Appendix~\ref{app:prompts}) for $20$\,s in $12$ trials per terrain and seed. We use the same four difficulty levels as in Table~\ref{tab:ablation}. Trials continue after a fall. At the final step, we align pelvis positions and yaw angles and average Euclidean position errors over all other links. Some targets are floor poses, so intended ground contact can count as a fall.

BFM-Zero has the smallest pose error on every surface, while SeeBFM falls least often on all three uneven terrains (Table~\ref{tab:goal}). A robot on the ground can still approximate a pelvis-relative pose. In seed $4728$, a level scan reduces SeeBFM's error on ascents from $115$ to $91$\,mm but raises the fall rate from $28.6\%$ to $68.3\%$.

Before testing, we allowed median error to rise by $20$\,mm and falls by $10$ percentage points relative to flat ground. SeeBFM exceeded the error tolerance on each uneven terrain in every seed ($20.1$--$39.8$\,mm). Falls increased by $11$--$13$ points on boxes.

In seed $4728$, omitting centering reduced flat-ground error from $79.6$ to $76.9$\,mm and stair-ascent error from $115.0$ to $102.5$\,mm. Falls on ascents changed from $28.6\%$ to $29.4\%$. Centering did not improve goal accuracy in this seed.
\section{Executing requests from text}
\label{app:language}

\subsection{From a request to a sequence of prompts}

Commands such as waving while walking require coordination over time. We retrieve a motion from $7{,}261$ flat-ground BONES-SEED training behaviors~\citep{bonesseed}, including mirrored clips. We hold the last prompt after playback or loop the active part for dance and travel.

For travel, we correct heading drift at each step. Let $\Delta\psi_t\in[-\pi,\pi)$ be pelvis yaw relative to the start in radians, positive to the left. We compute a turning prompt $d_{\rm yaw}$ of norm $16$ with Eq.~\eqref{eq:centered}, using uniform weights and signed pelvis yaw rate as the reward. We replace $z_t$ with
\[
  P\bigl(z_t-\operatorname{clip}(0.5\Delta\psi_t,-0.5,0.5)\,d_{\rm yaw}\bigr).
\]
Clipping limits the correction coefficient to $[-0.5,0.5]$. A leftward drift thus adds a rightward turn. The walking rewards in Section~\ref{sec:eval} use no correction.

\textbf{Recognizing a motion.}
To allow for changes in timing, we compare the execution with its reference and $20$ distractors by dynamic time warping. We hold the last reference pose for $2$\,s or repeat loops for at least $6$\,s. We sample at $10$\,Hz and standardize each feature over all reference frames. We give unit weight to squared errors in the $29$ joint angles. We double the weights for pelvis height above ground, forward and lateral speeds, yaw rate, and the two horizontal components of gravity in the pelvis frame. We divide the alignment cost by the combined sequence lengths. An execution passes if the robot avoids falling and no distractor is closer. Another recording of the same behavior passes in $87$--$88\%$ of trials. This test can miss errors in a specific gesture.

Of the initial behaviors, $6{,}908$ pass in at least six of twelve flat-ground trials. We remove $86$ whose measured translation or turn contradicts the description, leaving $6{,}822$.

\textbf{Selecting a motion.}
We fine-tune all-MiniLM-L6-v2~\citep{allminilm2021}, a Sentence Transformers encoder~\citep{sbert2019} based on MiniLM~\citep{minilm2020}. We bring descriptions of the same motion closer in embedding space and separate similar descriptions of different motions. Qwen3-8B~\citep{qwen3} rewrites the request. We retrieve $30$ candidates using both versions. Mirrored pairs share one slot. Qwen3-8B chooses a candidate from its descriptions or abstains. On abstention the robot stands.

Our baseline uses one fixed prompt per request. We train a multilayer perceptron on $1.38$ million BONES-SEED text--motion pairs to predict a centered mean embedding from text. The two systems also differ in retrieval, screening, and heading control, so the comparison cannot isolate the effect of using a sequence.

Figure~\ref{fig:hero} shows a selected baseline trial. The robot walks for $1.5$\,s before the crouch command. Of $32$ trials at four walking durations, $12$ robots stayed upright. Two kept each foot fully on a separate box with a height difference of at least $8$\,cm for the last $3$\,s. We show the deeper crouch.

\subsection{Command-specific checks}

\begin{table}[t]
  \centering
  \caption{Successful phrasings per command on flat ground (seed $2$). Bold marks commands that pass at least two of three phrasings. Walking and jogging must stay within $45^\circ$ of the initial heading. Speeds are in m/s.}
  \label{tab:text}
  \small
  \setlength{\tabcolsep}{3pt}
  \begin{tabular*}{\columnwidth}{@{\extracolsep{\fill}}l>{\raggedright\arraybackslash}p{0.43\columnwidth}cc@{}}
    \toprule
    Command & Check & \shortstack{One\\prompt} & \shortstack{Motion\\retrieval} \\
    \midrule
    Walk forward & $v_x\geq 0.3$ & 0 & \textbf{3} \\
    Slow walk & $0.05\leq v_x\leq 0.6$, $v_x<v_{\rm walk}$ & 0 & \textbf{2} \\
    Jog forward & $v_x\geq v_{\rm walk}+0.2$ & 0 & 0 \\
    Walk backward & $v_x\leq -0.15$ & 1 & \textbf{3} \\
    Step left & $v_y\geq 0.1$ and $v_y>|v_x|$ & 0 & \textbf{3} \\
    \addlinespace[2pt]
    Turn in place & $135$--$225^\circ$ net, never past $225^\circ$, at most $30^\circ$ net in the last $4$\,s, $v\leq 0.6$ & 0 & 0 \\
    Wave right hand & Right wrist up $\geq 50\%$ of steps & 0 & 0 \\
    Walk and wave & $v_x\geq 0.2$, right wrist up $\geq 15\%$ of steps & 0 & \textbf{3} \\
    \addlinespace[2pt]
    Crouch & Mean pelvis height $\leq 0.60$\,m & \textbf{2} & \textbf{3} \\
    Jump in place & Pelvis peak $\geq 0.08$\,m above its median, $v\leq 0.4$ & 0 & 0 \\
    Stand still & $v\leq 0.1$, absolute mean yaw rate $\leq 0.15$\,rad/s & \textbf{2} & \textbf{2} \\
    \midrule
    \multicolumn{2}{@{}l}{Commands passed} & 2/11 & 7/11 \\
    \bottomrule
  \end{tabular*}
\end{table}

\begin{figure}[t]
  \centering
  \includegraphics[width=\columnwidth]{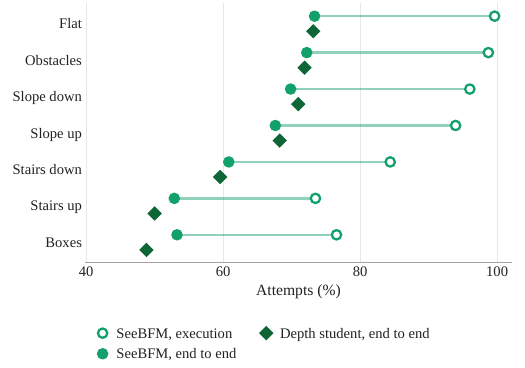}
  \caption{Trials on the $125$ requests used to tune retrieval. Open circles count successful execution of the assigned motion, including standing after abstention. Filled symbols also require a correct decision. Both rates use all eligible trials. We reuse the same decision across terrains.}
  \label{fig:words}
\end{figure}

We test medians across robots (Table~\ref{tab:text}). A phrasing fails if at least half the robots fall. We omit the first $2$\,s except for heading.

The four walks and turning serve as reward controls. In the pelvis heading frame, $v_x$, $v_y$, and $v$ denote mean forward velocity, leftward velocity, and planar speed. We set $v_{\rm walk}$ to the median $v_x$ for the $0.7$\,m/s control.

We count a wrist as raised when it is above the shoulder. Both waving commands require at least $0.5$\,Hz. The left wrist may be raised for at most $20\%$ of steps. We smooth lateral wrist velocity relative to the torso over five steps. Two reversals between speeds above $+0.1$ and below $-0.1$\,m/s count as one wave. We divide by the time the right wrist stays raised and assign zero frequency below $0.5$\,s.

Both systems pass crouching and standing still. Retrieval also passes four walks and walking while waving on both evaluation seeds and with the depth student. Neither system passes the separate wave command, which requires a raised wrist for $50\%$ of steps instead of $15\%$. Other failures include extra steps during turns and jumps that travel forward.

\subsection{Everyday requests on seven terrains}

We tuned retrieval on $125$ everyday requests and $12$ side-specific requests. An automated text judge compared requests with clip descriptions before scoring execution. The action and any stated side, direction, or speed had to match. We allowed changes of style but no extra actions. Five impossible requests called for abstention. Fourteen others had no matching clip, limiting correct decisions to $111$ of $125$. The judge accepted $92$ decisions, including four correct abstentions, and $10$ of the $12$ side-specific choices.

We test each decision on flat ground, obstacles, boxes, and both directions of slopes and stairs. Robots start within $2$\,m of the cell center with both feet clear. We exclude first-second falls as initialization failures. Each terrain and controller contributes $544$--$628$ trials (seed $2$), including unmatched requests.

The teacher reproduces the assigned motion in $99.6\%$ of flat-ground trials, $73.5\%$ on ascending stairs, and $76.6\%$ on boxes. Requiring a correct decision as well gives $73.3\%$ ($399/544$), $52.9\%$, and $53.3\%$ (Fig.~\ref{fig:words}). The depth student's combined rate differs by less than five percentage points on each terrain. Selection accounts for nearly all flat-ground failures.

\clearpage
\balance
\renewcommand{\bibfont}{\footnotesize\raggedright}
\setlength{\bibsep}{1pt plus 0.5pt minus 0.3pt}

\end{document}